%% file: main.tex
\documentclass[10pt,twocolumn,letterpaper]{article}

\usepackage[pagenumbers]{cvpr} 

\input{preamble}

\definecolor{cvprblue}{rgb}{0.21,0.49,0.74}
\usepackage[pagebackref,breaklinks,colorlinks,allcolors=cvprblue]{hyperref}

\usepackage[utf8]{inputenc} 
\usepackage[T1]{fontenc}    
\usepackage{hyperref}       
\usepackage{url}            
\usepackage{booktabs}       
\usepackage{amsfonts}       
\usepackage{nicefrac}       
\usepackage{microtype}      
\usepackage{xcolor}         
\usepackage{enumitem}
\usepackage{graphicx}
\usepackage{multirow}
\usepackage{mathtools}
\usepackage{amsmath,amsfonts,amssymb,amsthm,bbm}
\usepackage{mathabx}
\usepackage{algorithm}
\usepackage{algorithmic}
\usepackage{colortbl}
\usepackage{amssymb}
\definecolor{mygray}{gray}{0.9}
\usepackage{wrapfig} 
\usepackage{caption}
\usepackage{pifont}
\usepackage[table]{xcolor}

\newcommand{\method}{SnapRecall}

\def\confName{CVPR}
\def\confYear{2027}

\title{SnapRecall: Real-Time Video Understanding with Cumulative Memory Routing}

\author{
    {Minjoon Jung}\textsuperscript{\rm 1}~~~{Geonhwa Jeong}\textsuperscript{\rm 2}~~~Lorenzo Torresani\textsuperscript{\rm 1}\vspace{2mm}\\
    \textsuperscript{1}Northeastern University~~~\textsuperscript{2}Meta \\
    \tt\small{\{jung.minjo,\,l.torresani\}@northeastern.edu}~~~\tt\small{\{geonhwa\}@meta.com} \vspace{-3mm}
}

\begin{document}
\maketitle
\input{sec/0_abstract}  
\input{sec/1_intro}
\input{sec/2_related_work}
\input{sec/3_method}
\input{sec/4_experiment}
\input{sec/5_analysis}
\input{sec/6_conclusion}

\input{sec/LLM_statement}
{
    \small
    \bibliographystyle{ieeenat_fullname}
    \bibliography{main}
}

\input{sec/appendix}


\end{document}

%% file: preamble.tex
\definecolor{default}{RGB}{235,230,248}



%% file: sec/0_abstract.tex
\begin{abstract}
Real-time video assistants must understand ongoing events while recalling distant history under a fixed memory budget. Existing approaches retain or prune historical tokens, or compress them into a single evolving state, limiting either storage efficiency or selective access to past states. We present SnapRecall, a streaming VLM that preserves recent visual details through local attention and accumulates evicted tokens into a bounded bank of compact memory snapshots, each summarizing the stream up to its corresponding time. Each incoming token selectively reads these snapshots, and a learned gate fuses the resulting historical context with local attention. We further introduce a compact axis-aligned variant to reduce memory storage. SnapRecall matches or exceeds leading streaming VLMs in real-time perception and historical recall in OVO-Bench, using a smaller token budget, fewer training instructions, and substantially lower peak memory that remains constant over long streams. It also achieves strong results on StreamingBench, ProactiveVideoQA, and SPOT-Bench with promising proactive capabilities. 
All resources will be released on \href{https://minjoong507.github.io/projects/SnapRecall/}{our project page}.
\end{abstract}

%% file: sec/1_intro.tex
\section{Introduction}
Consider smart glasses assisting someone in the kitchen. Answering ``Did I already add salt?'' requires recalling an action from minutes ago, while warning that the pan is smoking requires recognizing what is happening now. Real-time video assistants, from wearable devices to home robots, face this constantly: they must respond to what is happening now and ground their answers in what happened long before. Under a fixed memory budget, these two needs compete, since every token spent on history is one less for current observations~\cite{shen2026simplestream, chen2026streamttt}. We call this the \emph{present--past trade-off}.

Existing streaming VLMs handle history in one of two ways. The first retains token-level representations, either retrieving a question-relevant subset from the KV caches of all past tokens~\cite{di2025rekv, chen2026streamingtom} or merging and pruning them down to a fixed number~\cite{yang2025streammem, kim2026infinipot, zhang2025flashvstream, zhang2026querystream}. Retrieval lets storage grow with stream length, while pruning permanently removes discarded tokens. The second strategy is to fold history into a compact state, as in StreamTTT~\cite{chen2026streamttt}, which writes evicted tokens into fast weights with gradient updates at inference time. This keeps storage fixed but comes at two costs: backpropagating at every step adds compute and GPU memory, and because all history lives in a single state, the model cannot select which historical state to read from. 

\begin{figure}[t]
    \centering
    \includegraphics[width=1.0\linewidth]{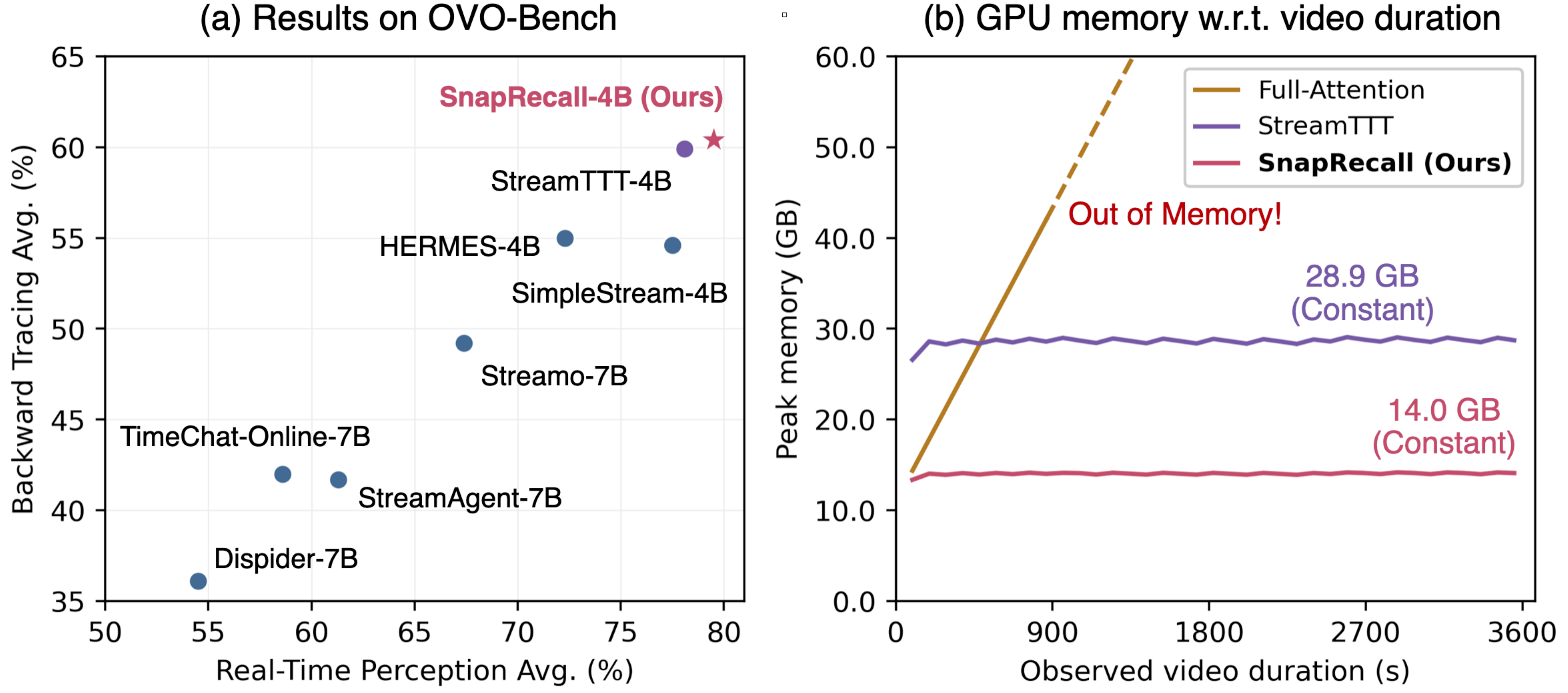}
    \caption{
    \textbf{Balanced perception and recall at constant, low GPU memory.} \textbf{(a)} \method~achieves a strong balance between real-time perception and long-range recall in OVO-Bench, \textbf{(b)} while keeping peak memory constant over hour-long streams. 
    }
    \label{fig:teaser}
    \vspace{-4mm}
\end{figure}
We present \method, which caches memory snapshots over time and lets each token retrieve the ones it needs. Our approach is inspired by Memory Caching~\cite{behrouz2026memory} (MC), which we significantly redesign to address two of its shortcomings for streaming video. First, MC relies entirely on recurrent memory, so even current observations are accessed only in compressed form, losing fine-grained details. Second, it lets the cache grow with sequence length, which does not fit a fixed real-time budget. Under our fixed-budget adaptation, MC nearly collapses on real-time perception without improving recall (Table~\ref{tab:design_choice}). 

\method~consists of two complementary branches. A local branch preserves recent fine-grained details through sliding-window attention, while a memory branch supplies historical context. When tokens leave the local window, their key--value associations are added to the preceding memory state, producing a new snapshot that summarizes the stream up to that point. This compact representation uses $8\times$ less storage than the corresponding raw KV caches. Every incoming token selectively retrieves and weights these snapshots, whose readouts are adaptively fused with local attention. \method~splits a fixed token budget between the two branches and evicts the oldest snapshots first, while their accumulated contributions remain in newer snapshots, keeping GPU memory low and constant. We also introduce an axis-aligned memory, a compact variant that follows the backbone's spatiotemporal rotary channel grouping.

As shown in Figure~\ref{fig:teaser}, \method~matches or exceeds the concurrent work StreamTTT on OVO-Bench~\cite{li2025ovobenchfarvideollmsrealworld} real-time perception (79.5 vs.\ 78.1) and backward tracing (60.4 vs.\ 59.9). It achieves these results using about half the peak GPU memory of StreamTTT (14.0 vs.\ 28.9 GB), fewer training instructions, and a tighter token budget, without test-time gradient updates. \method~achieves competitive results on StreamingBench~\cite{lin2026streamingbench} and demonstrates promising proactive capabilities on ProactiveVideoQA~\cite{wang2025proactivevideoqa} and SPOT-Bench~\cite{chatterjee2026don}. Extensive analyses validate our designs, reveal a shift from broad to concentrated routing across layers, and show that retaining fewer snapshots can substantially reduce computation while maintaining competitive accuracy.

Our contributions are threefold:
\begin{itemize}[leftmargin=*]
    \item We propose \method, a streaming VLM that combines local attention with cumulative memory routing under a fixed memory budget, with a compact axis-aligned variant.

    \item \method~balances real-time perception and historical recall efficiently, demonstrating competitive performance across four streaming benchmarks despite its compact size and token budget.

    \item Extensive analyses validate our design choices and characterize how selective routing and snapshot retention support effective real-time video understanding.
\end{itemize}

%% file: sec/2_related_work.tex
\section{Related Work}
\begin{figure*}[t]
    \centering
    \includegraphics[width=0.95\linewidth]{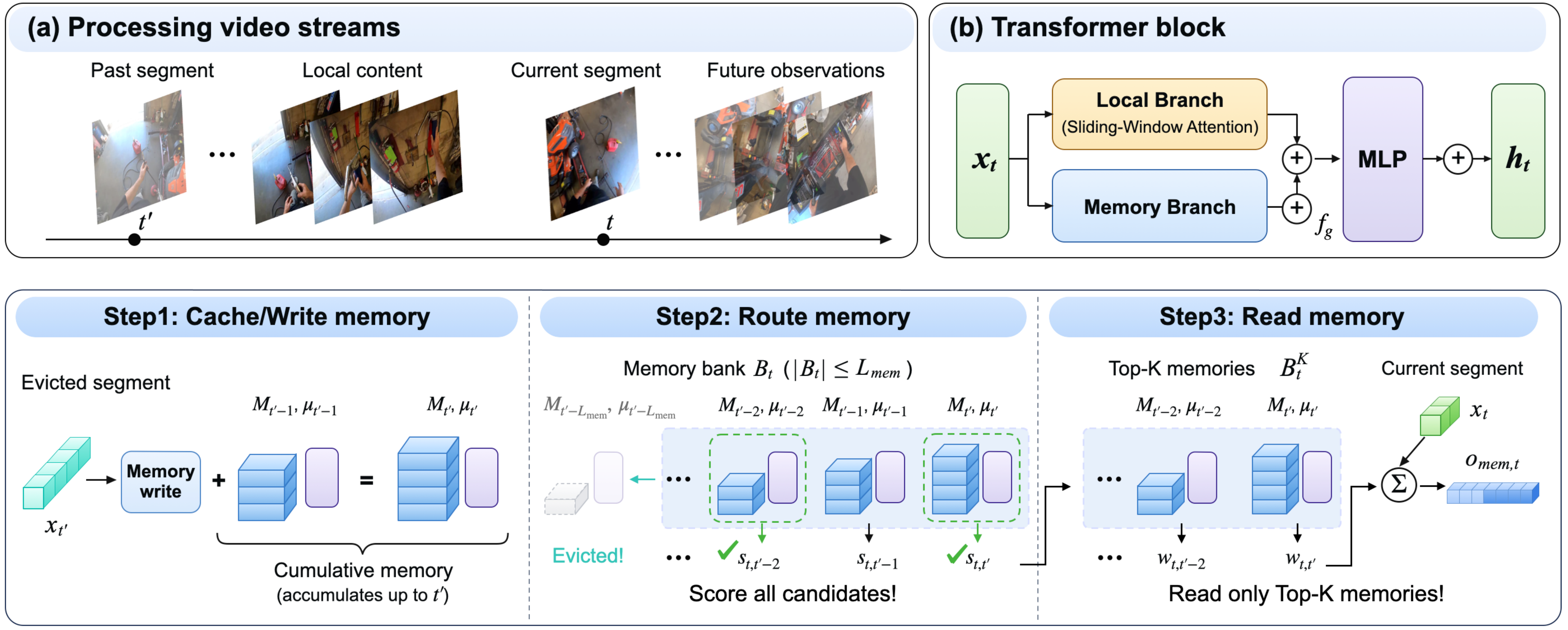}
    \caption{
    \textbf{Overview of \method.} \textbf{(a)} \method~progressively processes incoming video streams. \textbf{(b)} The local branch retains recent fine-grained details through a sliding-window attention, while the memory branch complements them with evolving historical information. Past segments leaving the local window are compressed into compact, cumulative memory snapshots, from which each current token selectively retrieves and weights memories. The storage of the local and memory branches is managed under a fixed token budget. 
    }
    \label{fig:method}
    \vspace{-2mm}
\end{figure*}
\noindent\textbf{Streaming video understanding.} 
Unlike the offline setting, where a model observes the entire video at once, streaming video understanding requires processing incoming frames sequentially and reasoning only over the observations so far. Recent advances in streaming VLMs have enabled real-time dialogue~\cite{chen2024videollmonline, chen2025live, yang2025livestar, xu2026streamingvlm}, long-horizon memory~\cite{zhang2025flashvstream, yao2025timechatonline, chen2026streamttt}, and proactive response timing~\cite{wang2025mmduet, wang2026mmduet2, qian2025dispider, wang2025streambridge, azad2026streamready, chatterjee2025memory}. These advances have demonstrated promising results across diverse streaming video benchmarks~\cite{wang2025omnimmi, li2025ovobenchfarvideollmsrealworld, lin2026streamingbench, wang2025proactivevideoqa, chatterjee2026don, huang2025online}.

\noindent \textbf{Memory for long video understanding.}
Offline VLMs handle long video understanding via token merging~\cite{song2024moviechat}, memory banks~\cite{he2024ma}, or spatiotemporal compression~\cite{shen2024longvu,zhang2024long}. Streaming VLMs maintain history as frames arrive by compressing visual tokens~\cite{zhang2025flashvstream,yao2025timechatonline} or retrieving KV caches~\cite{chen2026streamingtom,di2025rekv,yang2025streammem,kim2026infinipot,xiao2026mukv,zhang2026hermes}. StreamTTT~\cite{chen2026streamttt} adapts historical memory through fast weights but requires test-time gradient updates. In contrast, \method~keeps compact, cumulative memory snapshots with selective retrieval, without gradient updates during inference.

\noindent \textbf{Efficient long-context attention.}
Attention~\cite{vaswani2017attention} underpins models across various domains, but its quadratic cost limits long-context processing. 
Beyond sliding-window attention~\cite{beltagy2020longformer}, long-context methods compress history through linear attention~\cite{katharopoulos2020transformers, yang2024gla, yang2024deltanet}, recurrent and state-space models~\cite{peng2023rwkv, sun2023retnet, gu2023mamba, dao2024mamba2}, or test-time memory updates~\cite{sun2024ttt, behrouz2025titans}. Memory-augmented transformers combine compressed history with local attention~\cite{rae2020compressive, bulatov2022rmt, munkhdalai2024leave}, while Memory Caching~\cite{behrouz2026memory} retains recurrent states over time, increasing storage with sequence length. In streaming, StreamingLLM~\cite{xiao2024streamingllm} sustains unbounded generation with attention sinks, and StreamingVLM~\cite{xu2026streamingvlm} extends this to video. We formulate cumulative memory routing for real-time video and provide a detailed analysis of routing dynamics over cached snapshots, an aspect left unexplored in MC.

%% file: sec/3_method.tex
\section{Method}
As shown in Figure~\ref{fig:method}, \method~builds upon a pretrained VLM~\cite{bai2025qwen3} (\S\ref{sec:method-overview}). The model processes video causally, one segment at a time, through two complementary branches: local attention over recent tokens (\S\ref{sec:method-local-branch}) and selective routing over cached cumulative memory snapshots (\S\ref{sec:method-memory-branch}). A learned gate combines memory readouts with local attention outputs (\S\ref{sec:method-output-fusion-learning}). We then introduce an axis-aligned memory variant that further reduces storage (\S\ref{sec:method-axis}), followed by the streaming procedure that maintains a fixed memory budget (\S\ref{sec:method-processing}).


\subsection{Notation}
\label{sec:method-overview}
We split the stream into segments indexed by $t$, each covering $N$ visual tokens. At each decoder layer, let $\boldsymbol{h}_t^{\mathrm{in}},\boldsymbol{h}_t\in\mathbb{R}^{N\times D}$ be the input and output hidden states of segment $t$, with hidden width $D$. Both branches take $\boldsymbol{x}_t=\operatorname{RMSNorm}(\boldsymbol{h}_t^{\mathrm{in}})$, the backbone's pre-attention normalization, and project it with $W_q,W_k,W_v$ into per-head queries, keys, and values:
\begin{equation}
\boldsymbol{q}_t=\boldsymbol{x}_tW_q,\quad
\boldsymbol{k}_t=\boldsymbol{x}_tW_k,\quad
\boldsymbol{v}_t=\boldsymbol{x}_tW_v,
\end{equation}
where $\boldsymbol{q}_t,\boldsymbol{k}_t,\boldsymbol{v}_t\in\mathbb{R}^{N\times d}$, and $d$ is the head width. We apply the backbone's multimodal rotary embedding~\cite{wang2024qwen2vl} (mRoPE) to queries and keys, with channels grouped along temporal, height, and width axes. The local window holds the last $L_{\mathrm{local}}$ segments. We omit layer and head indices for brevity.


\subsection{Local Branch}
\label{sec:method-local-branch}
The local branch applies causal softmax attention over a sliding window~\cite{beltagy2020longformer} that advances one segment at a time, containing segments $\max(1,t{-}L_{\mathrm{local}}{+}1)$ through $t$. Let $\boldsymbol{k}_t^{\mathrm{loc}}$ and $\boldsymbol{v}_t^{\mathrm{loc}}$ denote their concatenated keys and values, and then the output is:
\begin{equation}
\boldsymbol{o}_{\mathrm{swa},t}
=
\operatorname{softmax}\!\left(
\frac{\boldsymbol{q}_t(\boldsymbol{k}_t^{\mathrm{loc}})^\top}{\sqrt{d}}
+\boldsymbol{A}_t
\right)\boldsymbol{v}_t^{\mathrm{loc}},
\label{eq:method-swa}
\end{equation}
where $\boldsymbol{A}_t$ is the causal mask, and $\boldsymbol{o}_{\mathrm{swa},t}$ is subsequently fused with the memory readout.


\subsection{Memory Branch}
\label{sec:method-memory-branch}
\noindent\textbf{Memory writing.}
Segments leaving the local window are incorporated into memory at every decoder layer and head. For an evicted segment indexed by $t'$, we accumulate its key--value associations into the preceding memory state~\cite{katharopoulos2020transformers}:
\begin{equation}
M_{t'}
= M_{t'-1} + \phi(\boldsymbol{k}_{t'})^\top\boldsymbol{v}_{t'}
\in\mathbb{R}^{d\times d},
\label{eq:memory-write}
\end{equation}
where $M_0=\boldsymbol{0}$, and $\phi(u)=\operatorname{ELU}(u)+1$ is applied element-wise. Each snapshot $M_{t'}$ thus summarizes the stream up to segment $t'$ and is cached in $\mathcal{B}_t$, which holds the $L_{\mathrm{mem}}$ most recent snapshots, evicting the oldest first. 

\noindent\textbf{Memory routing.} 
Each token reads Top-$K$ snapshots and weights them by a softmax over their routing scores $s_{t,t'}$:
\begin{equation}
w_{t,t'}
=
\begin{cases}
\dfrac{\exp(s_{t,t'})}
{\sum_{M_{t''}\in\mathcal{B}_t^K}\exp(s_{t,t''})},
& M_{t'}\in\mathcal{B}_t^K,\\
0, & \text{otherwise}.
\end{cases}
\label{eq:method-routing-weight}
\end{equation}
Selection and softmax normalization are applied independently to each token, yielding $w_{t,t'}\in\mathbb{R}^{N\times1}$ with zero entries for tokens that do not select $M_{t'}$.
Since cumulative snapshots share much of their historical content, we route using a descriptor of each snapshot's newest segment rather than the memory matrix itself. This separates snapshot selection from memory readout: the descriptor identifies a historical state, while the selected snapshot supplies cumulative context up to that point. We take $\boldsymbol{\mu}_{t'}$ as the mean input of segment $t'$ and cache it alongside $M_{t'}$:
\begin{equation}
    \boldsymbol{\mu}_{t'}=\frac{1}{N}\sum_{n=1}^{N}\boldsymbol{x}_{t',n}.
\end{equation}
The score compares each current token's routing query $\boldsymbol{u}_t$ with each descriptor $\boldsymbol{\mu}_{t'}$:
\begin{equation}
\boldsymbol{u}_t=\boldsymbol{x}_tW_u+\boldsymbol{b}_u,
\quad
s_{t,t'}
=\frac{\boldsymbol{u}_t\boldsymbol{\mu}_{t'}^\top}{\sqrt{D}}
\in\mathbb{R}^{N\times1},
\label{eq:method-routing-score}
\end{equation}
where $W_u \in\mathbb{R}^{D\times D}$ and $\boldsymbol{b}_u\in\mathbb{R}^{D}$ are zero-initialized. 

\noindent\textbf{Memory readout.}
Each token queries its selected snapshots and combines the results with its routing weights:
\begin{equation}
\boldsymbol{o}_{\mathrm{mem},t} 
=\sum_{M_{t'}\in\mathcal{B}_t^K} w_{t,t'}\odot\left(\phi(\boldsymbol{q}_t)M_{t'}\right),
\label{eq:method-read}
\end{equation}
where each token's routing weight is broadcast across the $d$ channels of its per-head readout.

\subsection{Output Fusion and Learning}
\label{sec:method-output-fusion-learning}
\noindent\textbf{Output fusion.} 
Both branch outputs pass through the backbone's shared output projection $W_O$ and are added to the residual stream, with a learned gate on the memory term:
\begin{gather}
\tilde{\boldsymbol{h}}_t
=
\boldsymbol{h}_t^{\mathrm{in}}
+\boldsymbol{o}_{\mathrm{swa},t}W_O
+f_g(\boldsymbol{x}_t)\odot
(\boldsymbol{o}_{\mathrm{mem},t}W_O), \\
f_g(\boldsymbol{x}_t)
=\sigma\!\left(
\boldsymbol{x}_tW_g+\boldsymbol{b}_g
\right),
\label{eq:method-fusion}
\end{gather}
where $W_g\in\mathbb{R}^{D\times D}$ and $\boldsymbol{b}_g\in\mathbb{R}^{D}$, so the gate is set per token and per channel. We initialize $W_g=\boldsymbol{0}$ and set $\boldsymbol{b}_g$ so that the gate starts at about $0.1$, letting the model bring in history gradually as the gate is learned. As in the backbone, $\tilde{\boldsymbol{h}}_t$ then passes through the feed-forward block with a residual connection, giving the layer output ${\boldsymbol{h}}_t$.

\noindent\textbf{Learning objective.} 
The model is trained to generate the target answer autoregressively, with the cross-entropy loss $\mathcal{L}_{\mathrm{CE}}$ applied only to answer tokens at their annotated response times. $\mathcal{L}_{\mathrm{CE}}$ updates the language backbone and the routing and fusion-gate parameters.

\begin{figure}[t]
    \centering
    \includegraphics[width=1.0\linewidth]{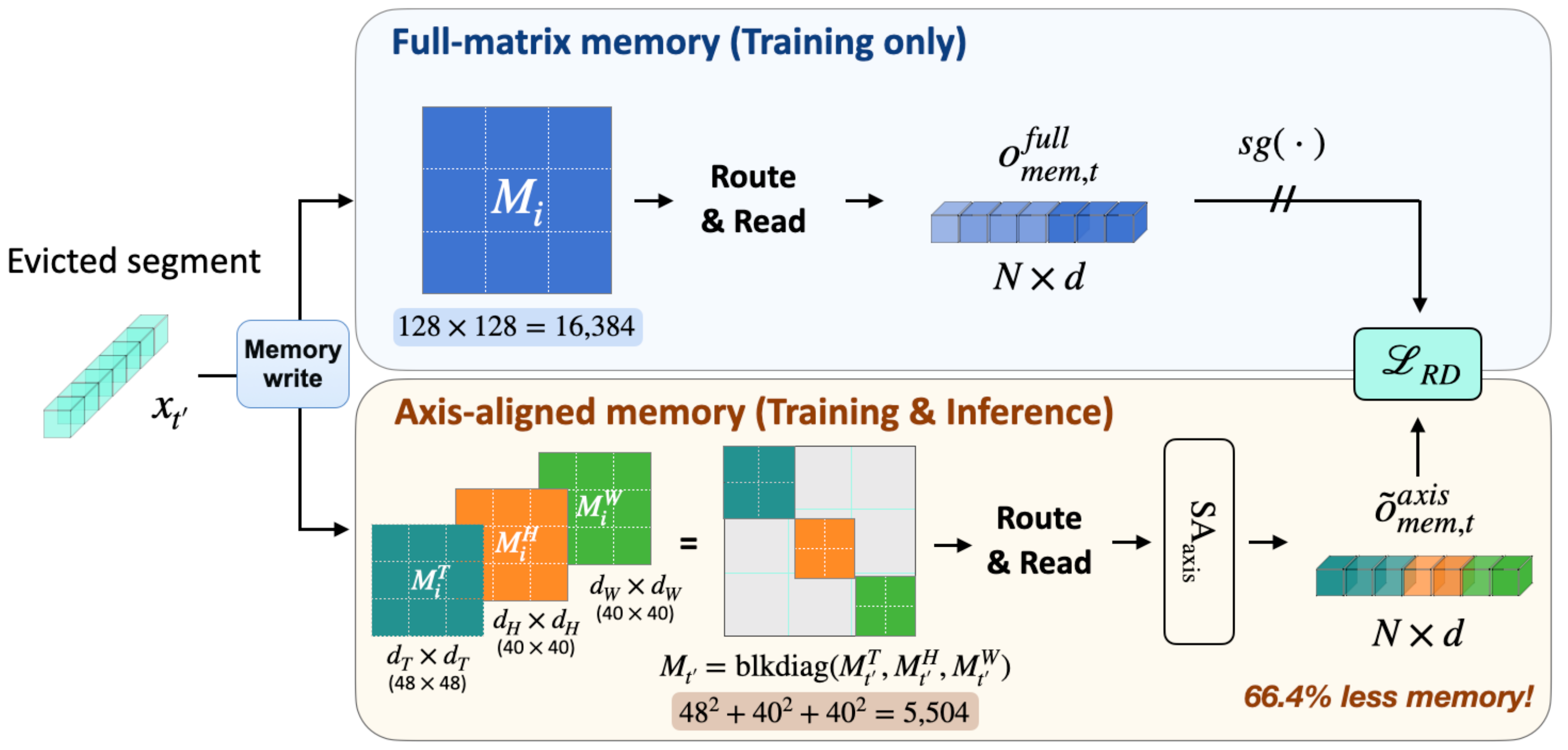}
    \caption{
    \textbf{Axis-aligned memory refinement.} The axis-aligned memory decomposes each memory into temporal, height, and width blocks. While efficient, it discards cross-axis interactions. To compensate, its readout is refined by $\mathrm{SA}_{\mathrm{axis}}$ and distilled from the full-matrix memory readout via $\mathcal{L}_{\mathrm{RD}}$. 
    }
    \label{fig:axis}
    \vspace{-3mm}
\end{figure}

\subsection{Axis-Aligned Memory}
\label{sec:method-axis}
In Eq.~\ref{eq:memory-write}, each full-matrix memory stores $d^2$ entries per head, covering associations across all channels. Our \emph{axis-aligned} variant retains only within-axis associations. Following the backbone's mRoPE channel grouping, we partition the channels into temporal, height, and width groups $\mathcal{I}_T$, $\mathcal{I}_H$, and $\mathcal{I}_W$, keeping rotary pairs together, and maintain one memory block per axis $a\in\{T,H,W\}$:
\begin{gather}
\boldsymbol{k}_{t'}^a = \boldsymbol{k}_{t'}[:,\mathcal{I}_a],
\quad
\boldsymbol{v}_{t'}^a = \boldsymbol{v}_{t'}[:,\mathcal{I}_a], \nonumber \\
M_{t'}^a = M_{t'-1}^a
+ \phi(\boldsymbol{k}_{t'}^a)^\top\boldsymbol{v}_{t'}^a
\in\mathbb{R}^{d_a\times d_a}.
\label{eq:method-axis-write}
\end{gather}
As shown in Figure~\ref{fig:axis}, this reduces memory entries per head by 66.4\%, from $d^2{=}16{,}384$ to $d_T^2+d_H^2+d_W^2{=}5{,}504$. Each query reads the corresponding axis block, and the three readouts are concatenated:
\begin{gather}
\boldsymbol{o}^{a}_{\mathrm{mem},t}
= \sum_{M_{t'}^a\in\mathcal{B}_t^K} w_{t,t'}\odot\left(\phi(\boldsymbol{q}^{a}_t)M^{a}_{t'}\right),
\quad a\in\{T,H,W\}, \nonumber \\
\boldsymbol{o}^{\mathrm{axis}}_{\mathrm{mem},t}
= \operatorname{Concat}\left(
\boldsymbol{o}^{T}_{\mathrm{mem},t},
\boldsymbol{o}^{H}_{\mathrm{mem},t},
\boldsymbol{o}^{W}_{\mathrm{mem},t}
\right).
\end{gather}
Since the blocks drop cross-axis associations, we refine the concatenated readout using a lightweight self-attention module $\operatorname{SA}_{\mathrm{axis}}$, distilled from the full-matrix memory readout:
\begin{gather}
\tilde{\boldsymbol{o}}^{\mathrm{axis}}_{\mathrm{mem},t} =
\operatorname{SA}_{\mathrm{axis}}\!\left(\boldsymbol{o}^{\mathrm{axis}}_{\mathrm{mem},t}\right), \\
\mathcal{L}_{\mathrm{RD}} =
\operatorname{MSE}\!\left(
\operatorname{sg}\!\left(\boldsymbol{o}^{\mathrm{full}}_{\mathrm{mem},t}\right),
\tilde{\boldsymbol{o}}^{\mathrm{axis}}_{\mathrm{mem},t}
\right),
\label{eq:method-readout-distillation}
\end{gather}
where $\operatorname{sg}(\cdot)$ denotes the stop-gradient operation.
$\mathcal{L}_{\mathrm{RD}}$ is averaged over tokens and decoder layers and updates $\operatorname{SA}_{\mathrm{axis}}$. The overall training objective is:
\begin{equation}
\mathcal{L}
=
\mathcal{L}_{\mathrm{CE}}
+
\lambda_{\mathrm{RD}}\mathcal{L}_{\mathrm{RD}}, \quad \lambda_{\mathrm{RD}}=0.1.
\label{eq:method-objective}
\end{equation}


\subsection{Streaming Processing and Token Budget}
\label{sec:method-processing}
\noindent\textbf{Input sequence.}
Let $P$ denote the system prefix, $Q$ the question, and $X^{-}$ the visual tokens observed before the question. For proactive responses, $X^{+}$ denotes additional visual tokens observed after the question and up to the response time. The model processes the following sequence causally:
\begin{equation}
    \mathcal{C} =
    \begin{cases}
    [P,\, X^{-},\, Q],          & \text{if retrospective},\\
    [P,\, X^{-},\, Q,\, X^{+}], & \text{if proactive}.
    \end{cases}
    \label{eq:method-contexts}
\end{equation}
Retrospective responses use the observations available when the question arrives, whereas proactive responses incorporate subsequent observations. We use globally continuous mRoPE indices~\cite{chen2026streamttt, xu2026streamingvlm}, which advance with the stream rather than resetting with the local window.
\input{tbl/benchmarks/ovo_streamingbench}

\input{tbl/benchmarks/proactivevqa_spot}

\noindent\textbf{Bounded memory.}
Both branches share a fixed token budget $c_{\mathrm{total}}=c_{\mathrm{local}}+c_{\mathrm{mem}}$, where $c_{\mathrm{local}}{=}NL_{\mathrm{local}}$ covers the local window and $c_{\mathrm{mem}}$ the memory bank $\mathcal{B}_t$. We count the bank in KV-cache-equivalent tokens. A segment's KV cache stores $2Nd$ BF16 entries per head, while a full-matrix snapshot stores $d^2$ FP32 entries. Accounting for precision, each snapshot requires about 12\% of the storage of a segment's KV cache for $N{=}1024$ and $d{=}128$. One snapshot thus costs as much as $d$ tokens, plus a small descriptor. When the bank is full, the oldest snapshot is evicted (FIFO), but its accumulated contributions remain in subsequent snapshots.

\noindent\textbf{Token budget allocation.}
We train with a 4K token budget and use a 1:1 allocation between the local and memory branches, \ie, $c_{\mathrm{local}}{=}c_{\mathrm{mem}}{=}2$K, which gives $L_{\mathrm{local}}{=}2$ and $L_{\mathrm{mem}}{=}16$ snapshots. At inference, we keep $c_{\mathrm{local}}{=}2$K and halve $c_{\mathrm{mem}}$ to 1K, which holds $L_{\mathrm{mem}}{=}8$ snapshots. Section~\ref{subsec:token_budget_efficiency} shows that the 1:1 split yields the most balanced present--past trade-off, and that halving $c_{\mathrm{mem}}$ at inference preserves accuracy while lowering latency. For the axis-aligned memory, we cache the same number of snapshots $L_{\mathrm{mem}}$ as the full model, reducing the bank footprint from 1K to about 0.3K tokens (\ie, total $\sim$2.4K).

%% file: tbl/benchmarks/ovo_streamingbench.tex
\begin{table*}[t]
\centering
\caption{\textbf{Results on StreamingBench and OVO-Bench.}
Best and second-best model results are bolded and underlined, respectively.
}
\label{tab:streaming&ovo-bench}
\resizebox{\textwidth}{!}{%
\begin{tabular}{lll c *{15}{c}}
\toprule
\multirow{2}{*}{\textbf{Method}}
& \multirow{2}{*}{\textbf{Input}}
& \multirow{2}{*}{\textbf{Size}}
& \textbf{RTVU}
& \multicolumn{7}{c}{\textbf{Real-Time Visual Perception}}
& \multicolumn{4}{c}{\textbf{Backward Tracing}}
& \multicolumn{4}{c}{\textbf{Forward Active Responding}} \\
\cmidrule(lr){4-4}
\cmidrule(lr){5-11}
\cmidrule(lr){12-15}
\cmidrule(lr){16-19}
& & & Avg.
& OCR & ACR & ATR & STU & FPD & OJR & Avg.
& EPM & ASI & HLD & Avg.
& REC & SSR & CRR & Avg. \\
\midrule

\rowcolor{lightgray}
Human & -- & -- & 91.4
& 94.0 & 92.6 & 94.8 & 92.7 & 91.1 & 94.0 & 93.2
& 92.6 & 93.0 & 91.4 & 92.3
& 95.5 & 89.7 & 93.6 & 92.9 \\
\midrule

\multicolumn{19}{l}{\textit{\textcolor{gray}{Offline VLMs}}} \\

Qwen2-VL~\cite{wang2024qwen2vl}
& 1 fps & 7B & 69.0
& 69.1 & 53.2 & 63.8 & 50.6 & 66.3 & 60.9 & 60.7
& 44.4 & \textbf{66.9} & 34.4 & 48.6
& 30.1 & 65.7 & 50.8 & 48.9 \\
LLaVA-OneVision~\cite{li2024llavaov}
& 32 & 7B & 71.1
& 67.1 & 58.7 & 69.8 & 49.4 & 71.3 & 60.3 & 62.8
& 52.5 & 58.8 & 23.7 & 45.0
& 24.8 & 66.9 & \underline{60.8} & 50.9 \\
LLaVA-NeXT-Video~\cite{zhang2024llavanextvideo}
& 64 & 7B & --
& 69.8 & 59.6 & 66.4 & 50.6 & 72.3 & 61.4 & 63.3
& 51.2 & \underline{64.2} & 9.7 & 41.7
& \underline{34.1} & 67.6 & \underline{60.8} & \underline{54.2} \\

\midrule
\multicolumn{19}{l}{\textit{\textcolor{gray}{Streaming VLMs}}} \\

VideoLLM-online~\cite{chen2024videollmonline}
& 2 fps & 8B & 35.9
& 8.1 & 23.9 & 12.1 & 14.0 & 45.5 & 21.2 & 20.8
& 22.2 & 18.8 & 12.2 & 17.7
& -- & -- & -- & -- \\
Flash-VStream~\cite{zhang2025flashvstream}
& 1 fps & 7B & 23.2
& 25.5 & 32.1 & 29.3 & 33.7 & 29.7 & 28.8 & 29.9
& 36.4 & 33.8 & 5.9 & 25.4
& 5.4 & 67.3 & 60.0 & 44.2 \\
Dispider~\cite{qian2025dispider}
& 1 fps & 7B & 67.6
& 57.7 & 49.5 & 62.1 & 44.9 & 61.4 & 51.6 & 54.5
& 48.5 & 55.4 & 4.3 & 36.1
& 18.0 & 37.4 & 48.8 & 34.7 \\
TimeChat-Online~\cite{yao2025timechatonline}
& 1 fps & 7B & 75.2
& 69.8 & 48.6 & 64.7 & 44.9 & 68.3 & 55.4 & 58.6
& 53.9 & 62.8 & 9.1 & 42.0
& 32.5 & 36.5 & 40.0 & 36.4 \\
StreamAgent~\cite{yang2025streamagent}
& 1 fps & 7B & 74.2
& 71.2 & 53.2 & 63.6 & 53.9 & 67.3 & 58.7 & 61.3
& 54.8 & 58.1 & 25.8 & 41.7
& \textbf{35.9} & 48.4 & 52.0 & 45.4 \\
Streamo~\cite{xia2026streaming}
& 2 fps & 7B & --
& 77.2 & 66.1 & 76.7 & 45.5 & 66.3 & 72.8 & 67.4
& 55.6 & 58.1 & 33.9 & 49.2
& 30.8 & 57.6 & \textbf{82.5} & \textbf{57.0} \\
SimpleStream~\cite{shen2026simplestream}
& 4 & 8B & \underline{80.5}
& \textbf{94.0} & \textbf{85.3} & \textbf{82.8} & \textbf{65.7} & 77.2 & \textbf{83.2} & \textbf{81.4}
& 51.9 & 58.1 & 52.1 & 54.0
& -- & -- & -- & -- \\

\midrule
\multicolumn{19}{l}{\textit{\textcolor{gray}{Streaming VLMs (Qwen3-VL-4B)}}} \\

SimpleStream~\cite{shen2026simplestream}
& 16 & 4B & --
& -- & -- & -- & -- & -- & -- & 77.5
& -- & -- & -- & 54.6
& -- & -- & -- & -- \\
HERMES~\cite{zhang2026hermes}
& 2 fps / 4K & 4B & 78.2
& 81.8 & 72.4 & 78.4 & \underline{59.5} & 75.2 & 66.3 & 72.3
& 55.8 & 63.5 & 45.7 & 55.0
& -- & -- & -- & -- \\
StreamTTT~\cite{chen2026streamttt}
& 2 fps / 4K & 4B & \textbf{81.3}
& \underline{91.3} & 80.7 & \underline{80.2} & 56.2 & \underline{82.2} & \underline{77.7} & 78.1
& \textbf{60.9} & 58.1 & \textbf{60.8} & \underline{59.9}
& -- & -- & -- & -- \\
\midrule
\rowcolor{default}
\textbf{\method} (Axis)
& 2 fps / 2.4K & 4B & 79.0
& \underline{91.3} & 81.7 & 76.7 & 59.0 & \underline{82.2} & 77.2 & 78.0
& 58.6 & 59.5 & \underline{58.6} & 58.9
& 25.2 & \textbf{73.0} & 47.1 & 48.4 \\
\rowcolor{default}
\textbf{\method} (Full)
& 2 fps / 3K & 4B & 79.8
& \textbf{94.0} & \underline{82.6} & 78.4 & 58.4 & \textbf{86.1} & \underline{77.7} & \underline{79.5}
& \underline{60.5} & 60.1 & \textbf{60.8} & \textbf{60.4}
& 24.6 & \underline{71.7} & 50.8 & 49.1 \\
\bottomrule
\end{tabular}%
}
\end{table*}

%% file: tbl/benchmarks/proactivevqa_spot.tex
\begin{table*}[t]
\centering
\begin{minipage}[t]{0.38\textwidth}
\centering
\captionof{table}{
\textbf{Results on ProactiveVideoQA.} 
}
\label{tab:proactivevideoqa-results}
\vspace{-1.3mm}
\resizebox{\linewidth}{!}{%
\begin{tabular}{lllcccc}
\toprule
\bf Method & \bf Input & \bf Size
& \bf WEB & \bf EGO & \bf TV & \bf VAD \\
\midrule
\textit{\textcolor{gray}{Offline VLMs}} \\
InternVL-2.5~\cite{wang2025internvideo2}
& 2 fps & 8B
& 48.2 & 57.8 & 41.5 & 21.5 \\
Qwen-2.5-VL~\cite{bai2025qwen2}
& 2 fps & 7B
& \underline{52.7} & 46.5 & 36.5 & 29.3 \\
\midrule
\textit{\textcolor{gray}{Streaming VLMs}} \\
VideoLLM-Online~\cite{chen2024videollmonline}
& 2 fps & 8B
& 25.9 & 25.0 & 18.3 & 25.0 \\
MMDuet~\cite{wang2025mmduet}
& 2 fps & 3B
& 38.9 & 46.0 & 21.1 & 27.4 \\
MMDuet2~\cite{wang2026mmduet2}
& 2 fps & 3B
& \textbf{53.3} & 33.6 & 43.4 & 28.9 \\
VideoChat3~\cite{li2026videochat3}
& 4 fps & 4B
& 39.6 & 32.3 & 39.6 & 38.9 \\
\midrule
\rowcolor{default}
\textbf{\method} (Axis)
& 2 fps / 2.4K & 4B
& 46.0 & \textbf{62.3} & \underline{48.4} & \textbf{42.6} \\
\rowcolor{default}
\textbf{\method} (Full)
& 2 fps / 3K & 4B
& 49.9 & \underline{61.8} & \textbf{49.3} & \underline{40.3} \\
\bottomrule
\end{tabular}%
}
\end{minipage}
\hfill
\begin{minipage}[t]{0.61\textwidth}
\centering
\captionof{table}{
\textbf{Results on SPOT-Bench.}
Timeliness-Score/ Timeliness-F1@5 (\%).
}
\label{tab:spotbench-results}
\vspace{-2mm}
\resizebox{\linewidth}{!}{%
\begin{tabular}{lllccccccc}
\toprule
\multirow{2}{*}{\bf Method}
& \multirow{2}{*}{\bf Input}
& \multirow{2}{*}{\bf Size}
& \multicolumn{2}{c}{\bf Detection}
& \multicolumn{2}{c}{\bf Interaction}
& \multicolumn{2}{c}{\bf Intervention}
& \bf Overall \\
\cmidrule(lr){4-5}
\cmidrule(lr){6-7}
\cmidrule(lr){8-9}
\cmidrule(lr){10-10}
& & & ABD & PNR & SQA & SPG & SI & UI & Avg. \\
\midrule
\multicolumn{10}{l}{MMDuet2~\cite{wang2026mmduet2}} \\
\quad + KVflush
& 1 fps & 3B
& 6.2/7.5
& 3.5/4.8
& \textbf{37.8}/5.3
& 2.6/3.0
& 0.0/0.0
& 0.0/0.0
& 8.4/3.4 \\
\quad + StreamingVLM
& 1 fps & 3B
& 1.0/1.7
& 4.9/6.6
& 31.0/4.0
& 1.0/2.2
& 0.0/0.0
& 0.0/0.0
& 6.3/2.4 \\

StreamingVLM~\cite{xu2026streamingvlm}
& 2 fps & 7B
& 8.2/4.8
& 5.5/2.1
& \underline{31.6}/0.9
& 1.2/0.3
& \underline{3.2}/\underline{0.7}
& 2.4/0.5
& 8.7/1.6 \\

AsynKV~\cite{chatterjee2026don}
& 1 fps & 7B
& 40.2/\textbf{22.6}
& 36.8/\textbf{19.5}
& 30.8/\textbf{18.0}
& 1.2/1.0
& 0.0/0.0
& 0.0/0.0
& 18.2/\textbf{10.2} \\

MiniCPM-o 4.5~\cite{cui2026minicpm}
& 2 fps & 8B
& 11.5/15.4
& 12.1/14.3
& 7.8/\underline{7.2}
& 3.1/\underline{5.2}
& 0.0/0.0
& 19.4/6.7
& 9.0/8.1 \\

JoyAI-VL~\cite{yao2026joyai}
& 2 fps & 12B
& 15.3/\underline{17.0}
& 32.2/\underline{15.6}
& 21.2/5.9
& \textbf{8.1}/\textbf{6.9}
& \textbf{5.0}/\textbf{2.3}
& 22.8/\textbf{10.2}
& 17.4/\underline{9.7} \\

\midrule
\rowcolor{default}
\textbf{\method} (Axis)
& 2 fps / 2.4K & 4B
& \textbf{45.2}/10.3 & \textbf{74.7}/6.3 & 17.6/6.3 & \underline{3.4}/2.1 & 0.0/0.0 & \textbf{43.0}/7.3 & \textbf{30.6}/5.4 \\
\rowcolor{default}
\textbf{\method} (Full)
& 2 fps / 3K & 4B
& \underline{44.7}/10.3 & \underline{69.9}/6.3 & 12.9/5.9 & 3.3/2.3 & 0.0/0.0 & \underline{42.1}/\underline{8.4} & \underline{28.8}/5.5 \\
\bottomrule
\end{tabular}%
}
\end{minipage}
\vspace{-2mm}
\end{table*}

%% file: sec/4_experiment.tex
\section{Experiments}
\subsection{Setup}
\noindent\textbf{Benchmarks.} We categorize tested benchmarks into two task settings. (1) \emph{Retrospective}: Real-Time Video Understanding (RTVU) in StreamingBench~\cite{lin2026streamingbench} and Real-Time Visual Perception in OVO-Bench~\cite{li2025ovobenchfarvideollmsrealworld} focus on ongoing observations, whereas Backward Tracing in OVO-Bench depends most on long-range recall. (2) \emph{Proactive}: Forward Active Responding in OVO-Bench, ProactiveVideoQA~\cite{wang2025proactivevideoqa}, and SPOT-Bench support this setting.

\noindent\textbf{Metrics.} We report accuracy (\%) for StreamingBench and OVO-Bench, PAUC at $\omega{=}0.5$ for ProactiveVideoQA, and Timeliness-Score/Timeliness-F1@5 for SPOT-Bench. For each model, we also report its size, input frame count or frame rate, and token budget where applicable.

\noindent\textbf{Implementation details.}
We train two variants of our model, with full-matrix (Full) and axis-aligned (Axis) memory, using Real-Time-112K~\cite{chen2026streamttt}, derived from Streamo-Instruct-465K~\cite{xia2026streaming}. We exclude the additional 119K offline video samples used by StreamTTT. We use 4 H200 GPUs, an effective batch size of 32, and 2 frames per second (fps) for training, and use a single H200 GPU for inference. Further details are provided in Appendix Section~\ref{appendix:sec:additional-training-details}.

\input{tbl/analysis/design_choice}
\subsection{Comparison with the State of the Art}
In Table~\ref{tab:streaming&ovo-bench}, our Full model shows a strong present--past balance on OVO-Bench, achieving the second-best real-time average and the best backward average, even against larger models. With the same backbone, it outperforms HERMES on StreamingBench and by a clear margin on most OVO-Bench subsets. Compared with StreamTTT, it achieves comparable real-time perception (79.5\% vs.\ 78.1\%) and backward tracing (60.4\% vs.\ 59.9\%), while trailing by 1.5 percentage points on StreamingBench. These results use only about half the peak GPU memory and fewer training instructions (\ie, 119K offline video samples excluded), a smaller token budget (3K vs.\ 4K), and no test-time gradient updates. The Axis variant maintains performance close to Full under a further reduced token budget. Appendix Table~\ref{tab:streamingbench-subsets} reports results across StreamingBench subtasks.

Our models also perform competitively in the proactive setting despite not explicitly modeling response states. They rank second and third among streaming VLMs on forward, behind Streamo. In Table~\ref{tab:proactivevideoqa-results}, our models collectively achieve the best PAUC on three of four domains. In Table~\ref{tab:spotbench-results}, our models achieve the two highest overall Timeliness-Scores on SPOT-Bench, outperforming AsynKV and JoyAI-VL, yet trail them in Timeliness-F1. This suggests that explicit response-timing supervision remains an important direction for improvement.

%% file: tbl/analysis/design_choice.tex
\newcommand{\designablation}[3]{%
\begin{subtable}[t]{0.32\textwidth}
    \centering
    \caption{\textbf{#1}}
    \scriptsize
    \begin{tabular*}{\linewidth}{
        @{\extracolsep{\fill}}lccc@{}
    }
        \toprule
        \textbf{#2} & Real-Time & Backward & Forward \\
        \midrule
        #3
        \bottomrule
    \end{tabular*}
\end{subtable}%
}

\begin{table*}[t]
\centering
\caption{
\textbf{Ablations on our designs.} We compare each design choice of \method~against its alternatives and report their average scores across OVO-Bench, verifying the contribution of each. We also utilize Video-MME and EgoSchema for offline application. 
}
\vspace{-2mm}
\label{tab:design_choice}
\setlength{\tabcolsep}{2pt}
\renewcommand{\arraystretch}{1.05}
\captionsetup[subtable]{
    font=scriptsize,
    labelfont=normalfont,
    justification=centering,
    singlelinecheck=false,
    margin=0pt,
    skip=4pt
}
\renewcommand{\thesubtable}{\roman{subtable}}

\designablation{Memory update.}{Method}{
    \rowcolor{default}
    Cumulative & \textbf{78.2} & 58.6 & \textbf{45.4} \\
    Segment-only & 58.7 & \textbf{60.7} & 42.2 \\
}\hfill
\designablation{Memory weighting.}{Method}{
    \rowcolor{default}
    Softmax & \textbf{78.2} & 58.6 & \textbf{45.4} \\
    Uniform & 54.9 & \textbf{59.2} & 40.6 \\
}\hfill
\designablation{Memory gate.}{Method}{
    \rowcolor{default}
    Input-dependent & \textbf{78.2} & \textbf{58.6} & \textbf{45.4} \\
    Channel-wise~\cite{chen2026streamttt} & 75.4 & 52.3 & 40.8 \\
}

\par\vspace{0.7em}

\designablation{Descriptor feature.}{Feature}{
    \rowcolor{default}
    $\boldsymbol{x}$ & \textbf{78.2} & 58.6 & \textbf{45.4} \\
    $\boldsymbol{k}$ & \textbf{78.2} & 55.4 & 45.0 \\
    $\boldsymbol{q}$ & 58.9 & \textbf{61.8} & 42.2 \\
    $\boldsymbol{v}$ & 58.8 & 60.8 & 43.3 \\
}\hfill
\designablation{Top-$K$ routing.}{$\boldsymbol{K}$}{
    1 & 77.5 & 56.0 & 45.1 \\
    2 & 76.2 & 57.1 & 42.4 \\
    \rowcolor{default}
    4 & 78.2 & \bf 58.6 & \bf 45.4 \\
    8 & \bf 78.5 & 58.3 & 43.5 \\
}\hfill
\designablation{Compressive memory-state methods. 
}{Method}{
    SWA-only & 66.7 & 45.4 & 38.3 \\
    Infini~\cite{munkhdalai2024leave} & 74.0 & 54.7 & 41.5 \\
    MC~\cite{behrouz2026memory} & 29.1 & 40.1 & 38.3 \\
    \rowcolor{default}
    \method & \textbf{78.2} & \textbf{58.6} & \textbf{45.4} \\
}

\par\vspace{0.7em}
\begin{subtable}[t]{0.36\textwidth}
    \centering
    \caption{\textbf{Memory routing with question content.}}
    \scriptsize
    \resizebox{\linewidth}{!}{%
    \begin{tabular}{lccc}
        \toprule
        \textbf{Method}
        & Real-Time & Backward & Forward \\
        \midrule
        \rowcolor{default}
        Routing query $\boldsymbol{u}_t$
        & \textbf{78.2}
        & \textbf{58.6}
        & \textbf{45.4} \\
        + $\boldsymbol{e}_{\mathrm{ques}}$ (Shared $W_u$)
        & 56.0 {\color{gray}\scriptsize (-22.2)}
        & 54.4 {\color{gray}\scriptsize (-4.2)}
        & 39.8 {\color{gray}\scriptsize (-5.6)} \\
        + $\boldsymbol{e}_{\mathrm{ques}}$ (Separate $W_{\mathrm{ques}}$)
        & 75.9 {\color{gray}\scriptsize (-2.3)}
        & 56.4 {\color{gray}\scriptsize (-2.2)}
        & 43.3 {\color{gray}\scriptsize (-2.1)} \\
        \bottomrule
    \end{tabular}%
    }
    \label{tab:query-agnostic-routing}
\end{subtable}
\hfill
\begin{subtable}[t]{0.43\textwidth}
    \centering
    \caption{\textbf{Axis-aligned memory refinement.}
    }
    \scriptsize
    \resizebox{\linewidth}{!}{%
    \begin{tabular}{lccccc}
        \toprule
        \textbf{Method}
        & \textbf{Size} (\%)
        & $\Delta P$ (M)
        & Real-Time & Backward & Forward \\
        \midrule
        \rowcolor{default}
        Full
        & 100.0 & 0.0
        & \textbf{78.2}
        & \textbf{58.6}
        & \textbf{45.4} \\
        Axis-aligned
        & 33.6 & 0.0
        & 69.6 {\color{gray}\scriptsize (-8.6)}
        & 44.8 {\color{gray}\scriptsize (-13.8)}
        & 30.6 {\color{gray}\scriptsize (-14.8)} \\
        Axis-aligned + $\operatorname{SA}_{\mathrm{axis}}$
        & 33.6 & +0.8
        & 72.8 {\color{gray}\scriptsize (-5.4)}
        & 50.6 {\color{gray}\scriptsize (-8.0)}
        & 38.6 {\color{gray}\scriptsize (-6.8)} \\
        Axis-aligned + $\operatorname{SA}_{\mathrm{axis}}$ + $\mathcal{L}_{\mathrm{RD}}$
        & 33.6 & +0.8
        & 72.6 {\color{gray}\scriptsize (-5.6)}
        & 55.6 {\color{gray}\scriptsize (-3.0)}
        & 40.4 {\color{gray}\scriptsize (-5.0)} \\
        \bottomrule
    \end{tabular}%
    }
    \label{tab:mc-matrix-storage-refinement}
\end{subtable}
\hfill
\begin{subtable}[t]{0.19\textwidth}
    \centering
    \caption{\textbf{Offline application.}}
    \scriptsize
    \resizebox{\linewidth}{!}{%
    \begin{tabular}{lc}
        \toprule
        \textbf{Method}
        & EgoSchema (subset) \\
        \midrule
        SWA-only
        
        & 38.6 \\
        StreamTTT~\cite{chen2026streamttt}
        
        & 47.4 {\color{blue}\scriptsize(+8.8)} \\
        \method~(Axis)
        & \textbf{56.0} {\color{blue}\scriptsize(+17.6)} \\
        \rowcolor{default}
        \method~(Full)
    
        & 55.6 {\color{blue}\scriptsize(+17.0)} \\
        \bottomrule
    \end{tabular}%
    }
    \label{tab:offline-application}
\end{subtable}
\vspace{-1mm}
\end{table*}

%% file: sec/5_analysis.tex
\section{Analysis}
Unless otherwise noted,  all experiments train models on 5K instructions subsampled from ActivityNet~\cite{krishna2017dense} using two H200 GPUs with an effective batch size of 16 for efficiency and evaluate with a single H200 GPU.

\subsection{Design Choices}
\label{subsec:design_choice}
In Table~\ref{tab:design_choice}, we start by validating our design choices through controlled ablations. Blue rows indicate the default configuration used across ablations.

\noindent\textbf{(i) Memory update.}  Segment-only update, which omits the predecessor $M_{t'-1}$ from Eq.~\ref{eq:memory-write}, marginally improves backward, yet sharply reduces real-time from 78.2\% to 58.7\%. Although storing segments independently may preserve distinct episodic information useful for historical recall, cumulative updates balance the present--past trade-off better.

\noindent\textbf{(ii) Memory weighting.} Uniform weighting assigns equal weights to all routed memories, yielding an unfavorable present--past trade-off: a marginal gain (+0.6) on backward comes at the cost of drops in real-time (-23.3) and forward (-4.8). These results suggest that selective weighting helps emphasize informative cues needed for timely decisions.

\noindent\textbf{(iii) Memory gate.} We replace our input-dependent gate $f_g(\boldsymbol{x}_t)$ with a channel-wise gate used in StreamTTT: a learnable vector applied element-wise to the history output, which weights each channel but does not depend on the current input. This degrades performance across all subsets, most notably reducing backward (-6.3). This suggests that letting the current input decide how much to draw from its memory readout is better suited in our design to evolving streams.

\noindent\textbf{(iv) Descriptor feature.} The different choices of features show different performance tendencies, likely reflecting their distinct roles in attention. $\boldsymbol{k}$ supports relevance matching with the current observation, while $\boldsymbol{q}$ and $\boldsymbol{v}$ are less directly aligned with this, although their suitability may depend on the task. We select $\boldsymbol{x}$ as the most suitable descriptor feature, potentially because it preserves more general contextual representation before role-specific projections.

\noindent\textbf{(v) Top-$K$ routing.}  
Performance varies only moderately with $K$. Top-4 achieves the highest backward and forward scores, and interestingly, even Top-1 remains competitive. Since the selected memories are already the highest-scoring candidates, increasing $K$ mostly adds lower-ranked memories that receive small routing weights. Given the much larger gaps in (i) and (ii), how memories are updated and weighted matters more than how many are selected.
\begin{figure*}[t]
    \centering
    \includegraphics[width=0.99\linewidth]{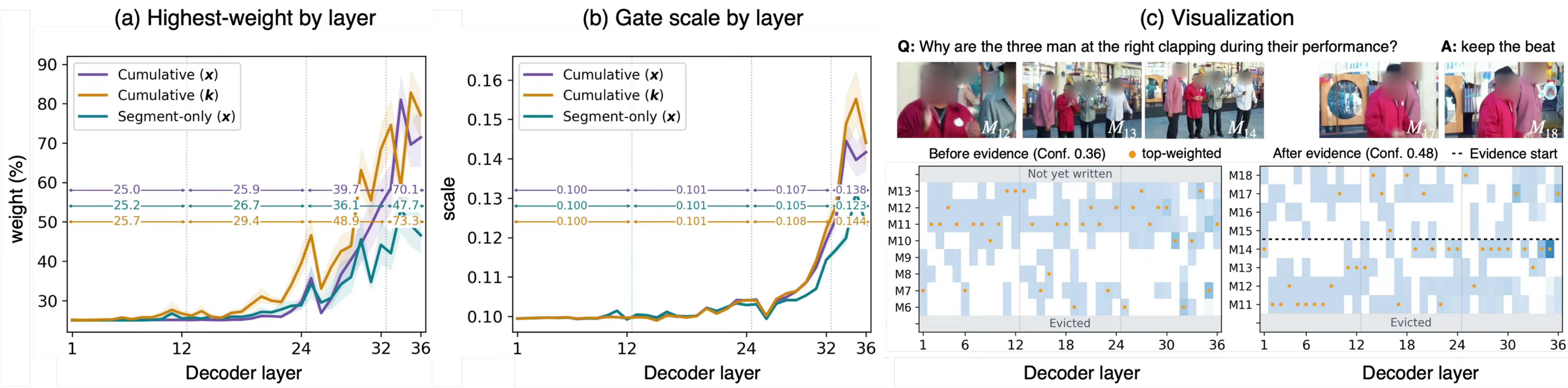}
    \caption{
    \textbf{Memory routing across layers.} \textbf{(a, b)} Highest-weight and gate scale for the answer-prefix tokens across layers, comparing different descriptor features and update rules. All increase toward deeper layers, indicating a shift from broad exploration to selective retrieval. 
    \textbf{(c)} Routing weights across decoder layers before and after visual evidence appears. Orange dots mark the top-weighted snapshots, and the dashed line indicates evidence onset. After evidence appears, confidence in the correct answer increases from 0.36 to 0.48.
    }
    \label{fig:routing}
    \vspace{-2mm}
\end{figure*}

\noindent\textbf{(vi) Compressive memory-state methods.}
We compare against three baselines under the same 4K-token budget: (1) SWA-only, which discards tokens outside the sliding window; (2) Infini-attention (Infini), built upon SWA-only with additional compressive memory with linear attention; and (3) Memory Caching (MC), which caches a recurrent memory state without a local attention pathway. Infini improves over SWA-only, whereas MC fails to improve it and nearly collapses on real-time (29.1\%). As previously mentioned, we attribute this to its memory-centric design, which relies entirely on compressed memory. In contrast, \method~outperforms all baselines across all subsets.

\noindent\textbf{(vii) Memory routing with question content.}
We examine whether incorporating question information improves memory routing. Specifically, we augment the routing query $\boldsymbol{u}_t$ with a question embedding $\boldsymbol{e}_{ques}$ through additive fusion, using either a shared projection $W_u$ or a separate projection $W_{\mathrm{ques}}$. Both variants are ineffective, with the shared projection causing a particularly large real-time drop (-22.2). Streaming representations should remain useful before a question arrives and across multiple questions about the same video. Conditioning routing on a particular question may reduce their generality for subsequent understanding.

\noindent\textbf{(viii) Axis-aligned memory refinement.}
We compare full-matrix and axis-aligned memories in terms of storage efficiency and performance, reporting matrix size and additional parameters relative to full-matrix memory. While efficient, axis-aligned memory alone performs poorly across all subsets, likely due to representational loss. However, introducing $\operatorname{SA}_{\mathrm{axis}}$ with only 0.8M additional parameters, together with distillation $\mathcal{L}_{\mathrm{RD}}$, substantially recovers the lost performance, narrowing the gap from 13.8 to 3.0 on backward and from 14.8 to 5.0 on forward. Such gaps are further reduced with more training data, as shown by the main results.

\noindent\textbf{(ix) Offline application.} 
We evaluate our models on offline long-video understanding using EgoSchema~\cite{mangalam2023egoschema} (public subset), against SWA-only and StreamTTT. For this experiment, our models and SWA-only are trained on Real-Time-112K under the same 4K-token budget, while StreamTTT uses the authors' released checkpoint. Our models show substantial improvements over SWA-only compared to StreamTTT, demonstrating its benefits for offline video understanding.

\subsection{Routing Dynamics}
\label{subsec:routing}
\noindent\textbf{Routing evolves from broad exploration to selective retrieval across layers.}
Figure~\ref{fig:routing} (a) and (b) analyze layer-wise memory routing by measuring the highest routing weight and gate scale for the answer prefix tokens on OVO-Bench. We compare three configurations: cumulative memory updates using $\boldsymbol{x}$- and $\boldsymbol{k}$-based descriptors and the segment-only update. All settings share the tendency that earlier layers access memories broadly with relatively uniform routing weights, whereas both the routing weight and gate scale increase substantially toward deeper layers. This suggests that the model first explores the memory bank to gather broad historical context, which then provides cues for deeper layers to selectively retrieve the memories needed for reasoning.

\noindent\textbf{Is concentrated routing functionally useful?}
Highest routing weights and gate scales are associated with better accuracy, as $\boldsymbol{x}$- and $\boldsymbol{k}$-based descriptors with the cumulative update exhibit stronger performance than the segment-only update, along with higher routing weights (70.1\%, 73.3\% vs. 47.7\%) and gate scales (0.138, 0.144 vs. 0.123). Note that this does not necessarily imply a focus on isolated or specific historical cues, since each cumulative memory integrates information from preceding states. Appendix Table~\ref{tab:flattening} shows that flattening routing at late layers worsens the present--past trade-off, supporting that this broad-to-concentration routing reflects a natural progression toward effective retrieval rather than merely producing peaked weights.

\noindent\textbf{Confidence increases as evidence becomes available.}
We sample 200 timestamp-annotated QA pairs from NExT-GQA~\cite{xiao2024can} and report confidence in correct answers and accuracy, averaged across evaluated timestamps, before and after evidence onset. After evidence is available, \method~increases average confidence ($55.0\%\rightarrow63.7\%$) and accuracy ($60.3\%\rightarrow71.4\%$). It outperforms SWA-only (71.4\% vs. 65.3\%), demonstrating its effectiveness beyond access to the visual evidence alone. Figure~\ref{fig:routing} (c) illustrates this: the confidence rises from 0.36 to 0.48. Note that these results support the role of subsequent reasoning in \method, rather than evidence localization; we elaborate on this distinction and further analyze in Appendix~\ref{appendix:subsec:routing}.

\begin{figure*}[t]
    \centering
    \includegraphics[width=0.99\linewidth]{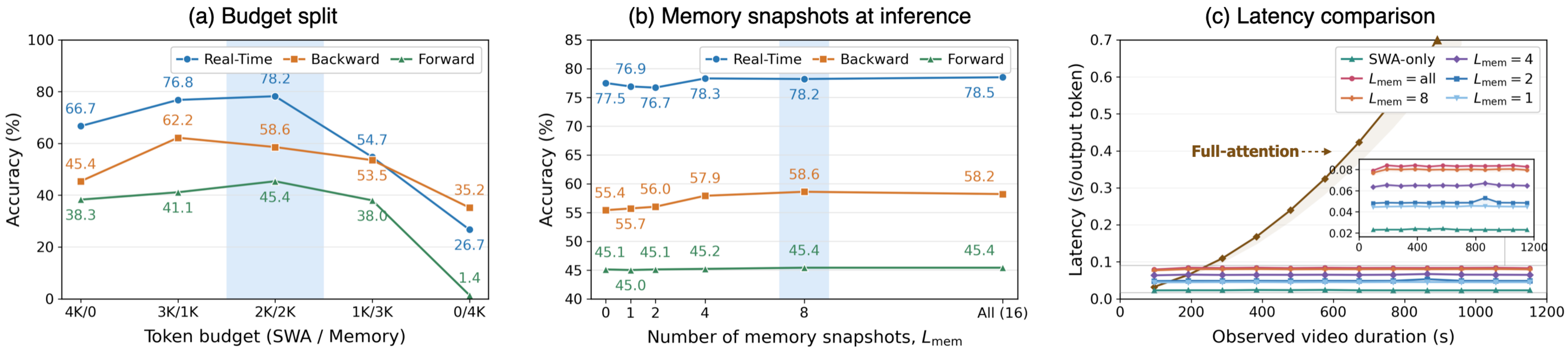}
    \caption{\textbf{Token budget allocations and latency of \method.}
    \textbf{(a)} The 2K/2K split (shaded blue band) is best on real-time and forward, while backward peaks at 3K/1K; memory alone collapses across all subsets. 
    \textbf{(b)} Retaining more $L_{\mathrm{mem}}$ at inference generally improves performance, most notably on backward.
    \textbf{(c)}
    \method~maintains constant, low latency, whereas full-attention grows with stream length. 
    }
    \label{fig:token_latency}
    \vspace{-2mm}
\end{figure*}

\subsection{Token Budget and Efficiency}
\label{subsec:token_budget_efficiency}
\noindent\textbf{Local and memory branches are complementary under a fixed budget.}
Figure~\ref{fig:token_latency} (a) compares separately trained models with different splits of the 4K-token budget between the local and memory branch. Allocating the entire budget to either side is harmful: SWA-only (4K/0 split) falls behind the balanced split on real-time (-11.5) and backward (-13.2), while memory-only (0/4K split) collapses across all subsets, with forward dropping to near zero. This is consistent with the degradation of MC in Table~\ref{tab:design_choice} (vi), indicating that compressed memory cannot substitute for direct access to real-time perception. Between the two extremes, backward peaks at the 3K/1K split (62.2\%), whereas shifting the budget further toward memory (1K/3K split) significantly reduces real-time from 78.2\% to 54.7\%. We adopt the equal 2K/2K split, which achieves the best real-time and forward performance, as our default for training.

\noindent\textbf{Memory snapshots help beyond historical recall.}
Figure~\ref{fig:token_latency} (b) varies the number of memory snapshots $L_{\mathrm{mem}}$ at inference. Retaining more snapshots improves backward from 55.4 ($L_{\mathrm{mem}}{=}0$) to 58.6 ($L_{\mathrm{mem}}{=}8$) and saturates afterwards (58.2 with $L_{\mathrm{mem}}{=}\text{all}$). Appendix Table~\ref{tab:ovo-across-m} shows that this benefit is most pronounced on Hallucination Detection (HLD), which requires confirming that the queried content never appears in the entire history: retaining at least four snapshots improves its accuracy (+6 or more). 

\noindent\textbf{Benefits persist without memory at inference.} Interestingly, even without holding any memory ($L_{\mathrm{mem}}{=}0$) with half the local window (2K vs. 4K), it outperforms SWA-only in (a) by a clear margin across all subsets (\eg, 77.6\% vs.\ 66.7\% on real-time and 55.4\% vs.\ 45.4\% on backward). Such results demonstrate that the advantage of our training yields more effective local representations and persists even when the snapshots are disabled at inference.

\noindent\textbf{\method~maintains constant latency over long streams.}
Figure~\ref{fig:token_latency} (c) shows that per-token latency of full-attention grows as the observed video duration grows, whereas \method~stays flat for every $L_{\mathrm{mem}}$, since the number of tokens and memories processed at each step is bounded regardless of the stream length. The latency overhead over SWA-only remains constant with stream length and can be controlled through the snapshot-bank capacity $L_{\mathrm{mem}}$. We choose $L_{\mathrm{mem}}{=}8$ at inference, given its balanced performance at lower latency than retaining all snapshots.

\begin{figure}[t]
    \centering
    \includegraphics[width=0.95\linewidth]{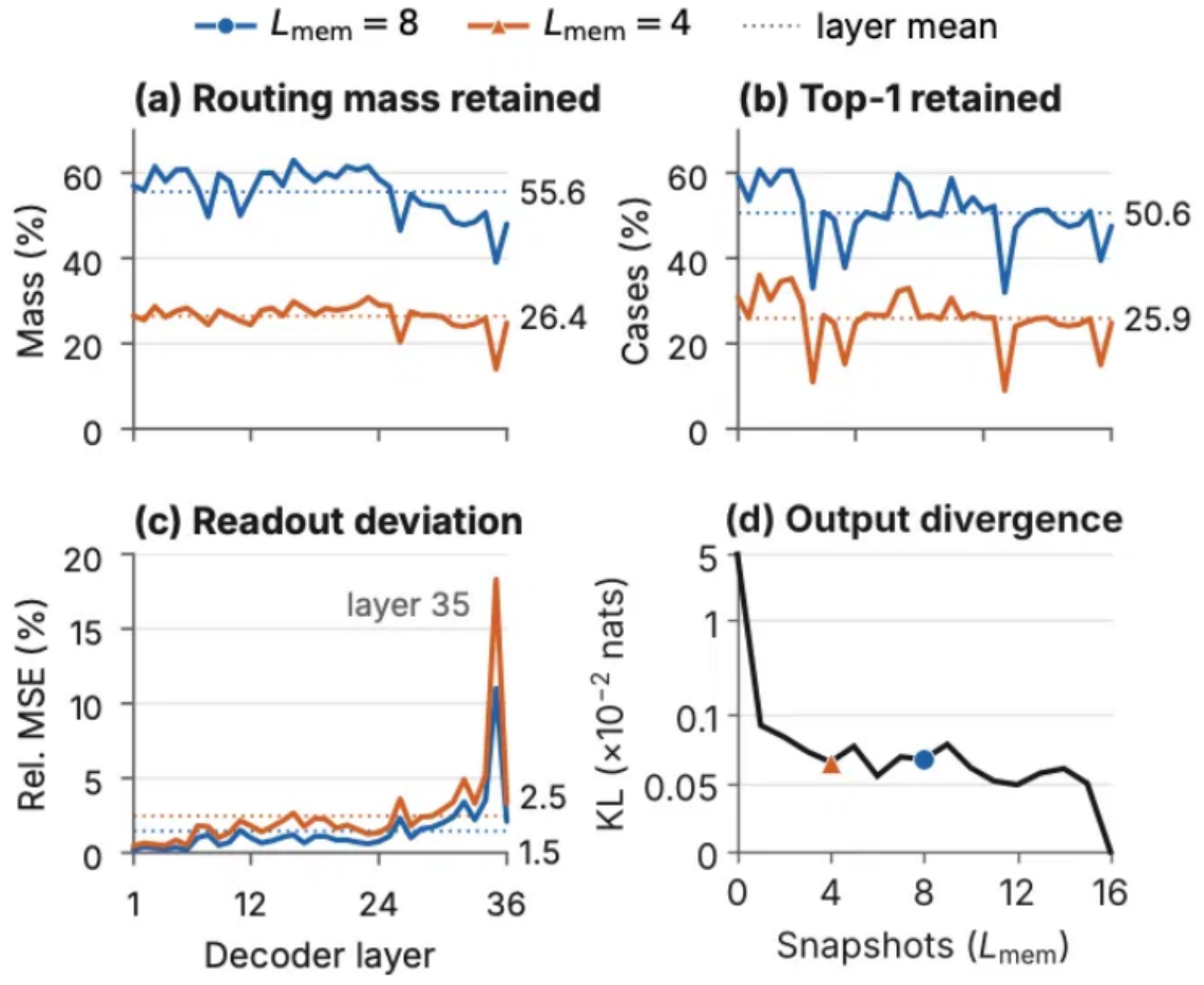}
    \vspace{-1mm}
    \caption{\textbf{Retention analysis.} 
    A substantial fraction of the routing mass \textbf{(a)}, and often the top-weighted snapshot \textbf{(b)}, is discarded. Nevertheless, the readout changes only marginally \textbf{(c)}. Likewise, the KL divergence between the answer distributions rises sharply only when very few snapshots are retained \textbf{(d)}.
    }
    \label{fig:retention}
    \vspace{-5mm}
\end{figure}

\noindent\textbf{Why does holding fewer snapshots cost so little?}
On 72 samples, 8 from each of the 9 real-time and backward subtasks, we measure the \emph{retained routing mass}~\cite{clark2019bert, chen2024image} $\rho_{\ell}(L_{\mathrm{mem}})=\sum_{M_j\in\mathcal{R}^{(L_{\mathrm{mem}})}} w^{\mathrm{all}}_{\ell,j}$, where $\mathcal{R}^{(L_{\mathrm{mem}})}$ is the set of the $L_{\mathrm{mem}}$ most recent snapshots and $w^{\mathrm{all}}_{\ell,j}$ is the routing weight of layer $\ell$ on $M_j$ under the full bank ($L_{\mathrm{mem}}{=}16$). Since weights alone do not determine the output~\cite{kobayashi2020attention}, we also measure the change in the memory readout and the KL divergence of the answer distribution from that of the full bank. Figure~\ref{fig:retention} shows that the risk is real: $L_{\mathrm{mem}}{=}8$ retains only about half of the routing mass and preserves the original top-weighted snapshot in roughly half of the evaluated cases, and $L_{\mathrm{mem}}{=}4$ about a quarter. This also empirically supports that the model explores snapshots broadly across the memory bank, not merely the most recent ones. Nevertheless, the readout barely changes, with average relative MSEs of only 1.5\% and 2.5\%. Although the deviation peaks at layer 35, the KL divergence rises sharply when very few snapshots are retained. Overall, the history in a discarded older snapshot is one version of accumulated history and is still contained in the newer ones, whose readouts serve as plausible substitutes.

%% file: sec/6_conclusion.tex
\section{Conclusion}
We have introduced \method. Despite its compact size and strict token budget, it achieves competitive performance with leading streaming VLMs across StreamingBench, OVO-Bench, ProactiveVideoQA, and SPOT-Bench. It matches or exceeds the concurrent model StreamTTT on OVO-Bench real-time perception and historical recall with fewer training instructions and tokens, approximately half the peak GPU memory, and no test-time gradient updates. Its axis-aligned memory variant further reduces memory storage while preserving strong performance. Extensive analyses establish the complementary roles of local attention and cumulative memory, the utility of concentrated routing, and robustness to snapshot eviction. These findings demonstrate that our compact cumulative memory routing provides effective historical context for real-time video understanding. 
\clearpage
\noindent\textbf{Limitations.} Although cumulative snapshots incorporate contributions from the entire observed stream, their fixed-size representations are lossy and do not guarantee reliable recovery of fine-grained details over arbitrarily long histories. \method~also does not explicitly learn when to respond, limiting its Timeliness-F1 on SPOT-Bench. Future work will explore broader capabilities in real-time video understanding by scaling up the model and training data.

\section*{Acknowledgements}
This work was funded in part by Northeastern University startup funds and the President Joseph E. Aoun Chair. Experiments were run on Northeastern University's Explorer cluster and on the Massachusetts Green High Performance Computing Center (MGHPCC) AI Computing Resource (AICR), established through the Massachusetts AI Hub. We thank Northeastern's Research Computing team for their support.

%% file: sec/LLM_statement.tex





%% file: sec/appendix.tex
\clearpage
\setcounter{section}{0}
\appendix

In this file, we provide additional details as follows:

\begin{enumerate}[label=\Alph*.]
    \item \textbf{Additional Training Details.} This section provides additional details of our training process, including hyperparameters and other configurations.

    \item \textbf{Additional Experiments.} This section includes experiment results that are not included in the main paper. We provide further analysis on the routing behavior and token budgets. Additionally, we report results across all subtasks in RTVU on StreamingBench.
\end{enumerate}

\section{Additional Training Details}
\label{appendix:sec:additional-training-details}
\noindent\textbf{Initialization.} We initialize \method~from the pretrained Qwen3-VL-4B-Instruct backbone and fine-tune the language model and memory modules, while freezing the vision encoder and multimodal merger. We use AdamW with $\beta_1{=}0.9,\beta_2{=}0.999$, $\epsilon{=}10^{-8}$, and zero weight decay. The peak learning rates are $2{\times}10^{-6}$ for the language backbone and $10^{-4}$ for the independent routing $W_u$ and fusion-gate $W_g$ projections. Both groups follow cosine decay with linear warmup over the first 3\% of optimization steps. We clip the global gradient norm to 1.0 and use an effective batch size of 32, implemented with four H200 GPUs, four samples per GPU, and two gradient-accumulation steps. Training uses BF16, TF32, DeepSpeed ZeRO-3, and gradient checkpointing, with random seed 42 and no LoRA.

\noindent\textbf{Training data.} We use 111,293 available instructions from RealTimeVideo-Instruct-112K~\cite{chen2026streamttt}; 809 instructions with unavailable videos are skipped. The one-epoch schedule comprises 3,478 optimizer steps. Videos are sampled at a target rate of 2 FPS, capped at 480 frames, with a spatial budget of 128 tokens per frame.

\begin{figure}[t]
    \centering
    \includegraphics[width=0.95\linewidth]{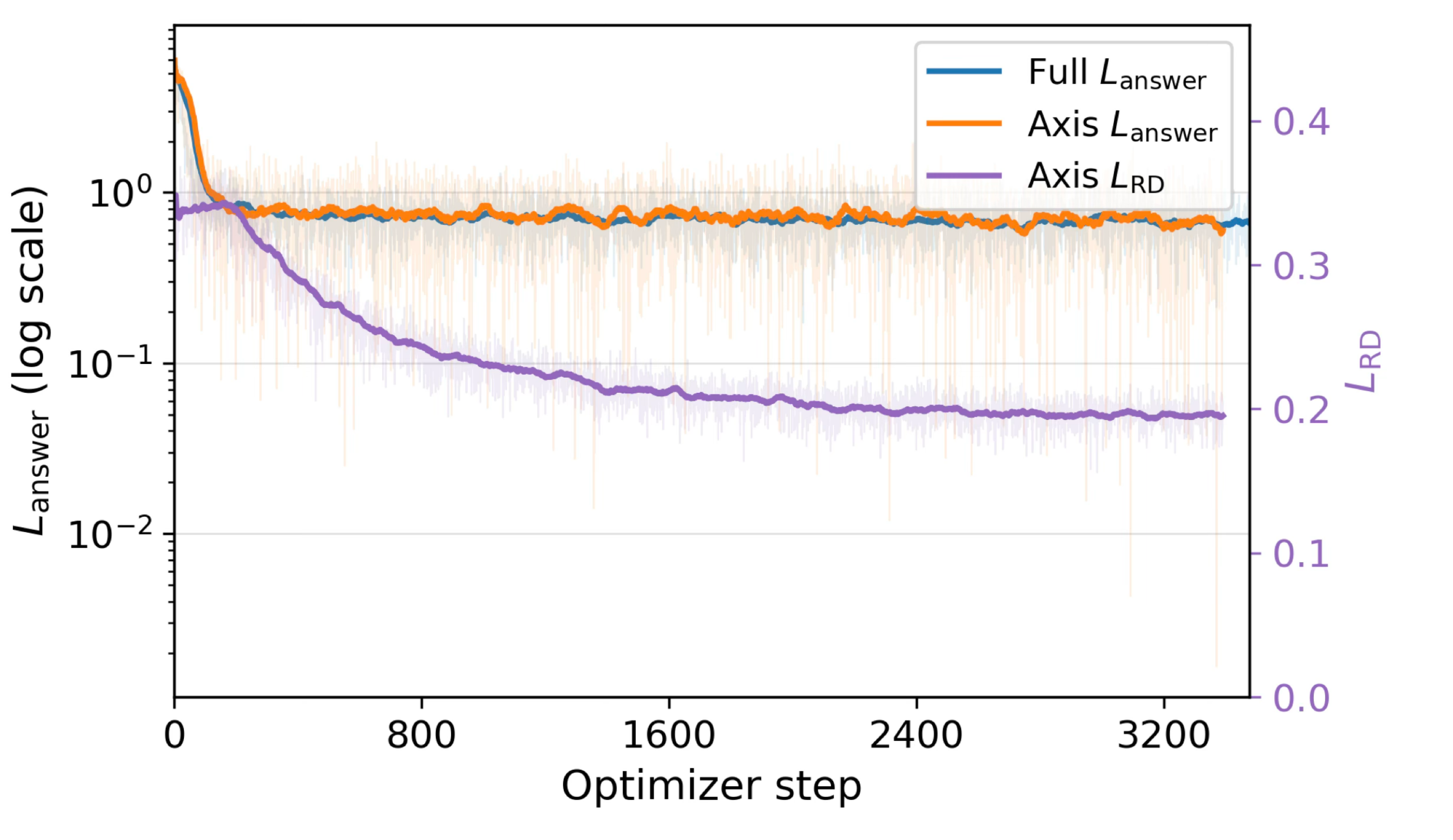}
    \caption{
    \textbf{Loss curves across optimization steps.} Both losses are optimized as steps increase.
    }
    \label{fig:loss_curves}
\end{figure}

\noindent\textbf{Loss optimization.} Figure~\ref{fig:loss_curves} shows loss curves during optimization. The axis-attention module $\mathrm{SA}_{\mathrm{axis}}$ also uses a peak learning rate of $10^{-4}$. We optimize $\mathcal{L}{=}\mathcal{L}_{\mathrm{answer}}+ 0.1\mathcal{L}_{\mathrm{RD}}$, with a relative-MSE normalization floor of $10^{-4}$. The distillation term updates only the axis-attention mixer; answer supervision updates all trainable components. The Full model takes around 3 days, and the axis model takes around 7 days.

\section{Additional Experiments}
\subsection{Routing Dynamics}
\label{appendix:subsec:routing}
\noindent\textbf{Flattening late-layer routing worsens the present-past trade-off.}
To examine whether late-layer concentration is beneficial, we divide the routing scores in Eq.~\ref{eq:method-routing-weight} by a layer-wise flattening factor that increases linearly from 1 at the first layer to $\kappa$ at the last, encouraging more uniform routing in later layers. Table~\ref{tab:flattening} shows that this worsens the present--past trade-off: $1\rightarrow2$ degrades all subsets, and $1\rightarrow4$ reduces real-time by 18.2\% while improving backward by 4.4\%. These results suggest that late-layer concentration reflects effective retrieval rather than degenerate behavior.
\input{tbl/appendix/routing_flatten}

\noindent\textbf{Why do routing weights not directly indicate visual evidence?}
Routing retrieves context that complements local observations, rather than explicitly localizing evidence. Our design does not explicitly condition routing on the question content; instead, each incoming token retrieves memories at each layer as the stream unfolds. Each snapshot cumulatively summarizes the preceding stream, so its timestamp marks an update rather than the location of its contents. Evidence may therefore be represented in multiple later snapshots, while earlier snapshots may provide complementary context for interpreting current observations. Overall, routing operates at each layer throughout the video stream, rather than selecting memories based on question–answer relevance.


\begin{figure}[t]
    \centering
    \includegraphics[width=0.95\linewidth]{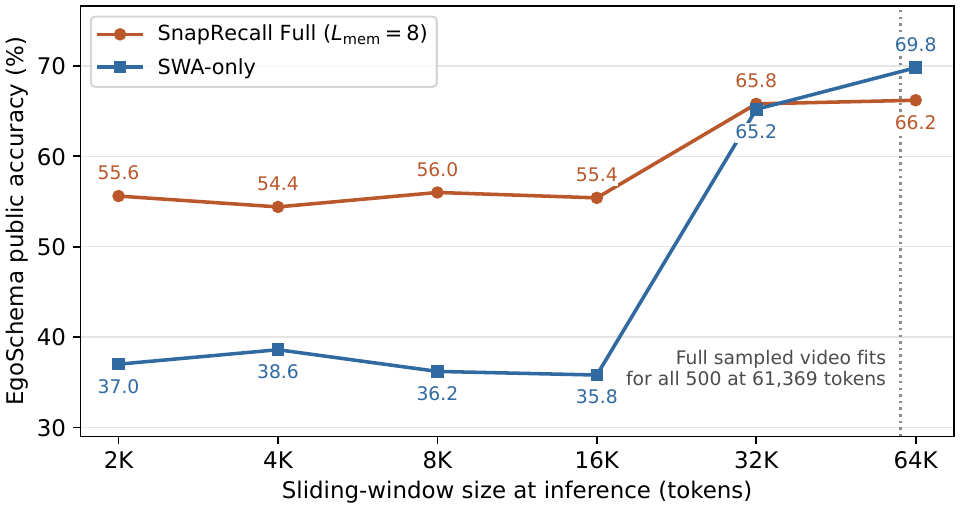}
    \caption{
    \textbf{Results on EgoSchema public subset across different window sizes at inference.} We fix $c_{\mathrm{mem}}$ to 1K across all swa sizes.
    }
    \label{fig:egoeschema-increase-swa}
\end{figure}
\input{tbl/appendix/streamingbench}
\input{tbl/appendix/ovo_across_M}
\subsection{Results on StreamingBench.} 
In Table~\ref{tab:streamingbench-subsets}, we present the full evaluation results on RTVU set in StreamingBench. \method~shows competitive performance with leading streaming VLMs across most subtasks.

\subsection{Token Budget}
\noindent\textbf{Increasing $c_{\mathrm{local}}$ on EgoSchema at inference.}
Figure~\ref{fig:egoeschema-increase-swa} evaluates different local window sizes on the EgoSchema public subset, with $c_{\mathrm{mem}}$ fixed at 1K for \method. \method~substantially outperforms SWA-only at 2K--16K, while the gap narrows at 32K. At 64K, where the full sampled video fits within the local window for all examples, SWA-only performs better. These results highlight the benefit of cumulative memory when the local window cannot retain the full video.

\noindent\textbf{Results across $L_{\mathrm{mem}}$ on subtasts in OVO-Bench at inference.} Table~\ref{tab:ovo-across-m} shows performance on subtasks in OVO-Bench across $L_{\mathrm{mem}}$. As previously mentioned in Section~\ref{subsec:token_budget_efficiency}, retaining at least 4 snapshots demonstrates better performance on backward, especially for HLD, than fewer snapshots.

%% file: tbl/appendix/routing_flatten.tex
\begin{table}[t]
\centering
\caption{
\textbf{Effect of flattening late-layer routing.} $1\rightarrow\tau$ divides the routing scores in Eq.~\ref{eq:method-routing-weight} by a layer-wise flattening factor that increases linearly from 1 at the first layer to $\tau$ at the last. This makes more uniform routing in deep layers.
}
\label{tab:flattening}
\begin{tabular}{lccc}
\toprule
\bf Flattening & Real-Time & Backward & Forward \\
\midrule
\rowcolor{default}
$1\rightarrow1$ & \bf 78.2 & 58.6 & \bf 45.4 \\
$1\rightarrow2$ & 76.0 & 54.8 & 43.4 \\
$1\rightarrow4$ & 60.0 & \bf 63.0 & 42.9 \\
\bottomrule
\end{tabular}
\end{table}

%% file: tbl/appendix/streamingbench.tex
\begin{table*}[t]
\centering
\caption{\textbf{Results on StreamingBench.}
Best and second-best model results are bolded and underlined, respectively.
}
\label{tab:streamingbench-subsets}
\resizebox{\textwidth}{!}{%
\begin{tabular}{lll*{11}{c}}
\toprule
\multirow{2}{*}{\bf Method} & \multirow{2}{*}{\bf Input} & \multirow{2}{*}{\bf Size} & \multicolumn{11}{c}{\bf Real-Time Visual Understanding} \\
\cmidrule(lr){4-14}
& & 
& OP & CR & CS
& ATP & EU & TR & PR
& SU & ACP & CT & Avg. \\
\midrule
\rowcolor{lightgray}
Human & -- & -- & 89.5 & 92.0 & 93.6 & 91.5 & 95.7 & 92.5 & 88.0 & 88.8 & 89.7 & 91.3 & 91.5 \\
\midrule
\multicolumn{14}{l}{\textit{\textcolor{gray}{Proprietary VLMs}}} \\
Gemini 1.5 Pro~\cite{reid2024gemini1.5} & 1 fps & -- & 79.0 & \underline{80.5} & 83.5 & 79.7 & \textbf{80.0} & \underline{84.7} & 77.8 & 64.2 & 72.0 & 48.7 & 75.7 \\
GPT-4o~\cite{hurst2024gpt4o} & 64 & -- & 77.1 & \underline{80.5} & 83.9 & 76.5 & 70.2 & 83.8 & 66.7 & 62.2 & 69.1 & 49.2 & 73.3 \\
\midrule
\multicolumn{14}{l}{\textit{\textcolor{gray}{Offline VLMs}}} \\
Video-LLaMA2~\cite{cheng2024videollama2} & 32 & 7B & 55.9 & 55.5 & 57.4 & 58.2 & 52.8 & 43.6 & 39.8 & 42.7 & 45.6 & 35.2 & 49.5 \\
LongVA~\cite{zhang2024long} & 128 & 7B & 70.0 & 63.3 & 61.2 & 70.9 & 62.7 & 59.5 & 61.1 & 53.7 & 54.7 & 34.7 & 60.0 \\
LLaVA-NeXT-Video~\cite{zhang2024llavanextvideo} & 64 & 32B & 78.2 & 70.3 & 73.8 & 76.8 & 63.4 & 69.8 & 57.4 & 56.1 & 64.3 & 38.9 & 67.0 \\
MiniCPM-V 2.6~\cite{yao2024minicpm} & 32 & 8B & 71.9 & 71.1 & 77.9 & 75.8 & 64.6 & 65.7 & 70.4 & 56.1 & 62.3 & \underline{53.4} & 67.4 \\
LLaVA-OneVision~\cite{li2024llavaov} & 32 & 7B & 80.4 & 74.2 & 76.0 & 80.7 & 72.7 & 71.7 & 67.6 & 65.5 & 65.7 & 45.1 & 71.1 \\
Qwen2.5-VL~\cite{bai2025qwen2} & 1 fps & 7B & 78.3 & \underline{80.5} & 78.9 & 80.5 & 76.7 & 78.5 & 79.6 & 63.4 & 66.2 & 53.2 & 73.7 \\
\midrule
\multicolumn{14}{l}{\textit{\textcolor{gray}{Streaming VLMs}}} \\
Flash-VStream~\cite{zhang2025flashvstream} & -- & 7B & 25.9 & 43.6 & 24.9 & 23.9 & 27.3 & 13.1 & 18.5 & 25.2 & 23.9 & 48.7 & 23.2 \\
VideoLLM-online~\cite{chen2024videollmonline} & 2 fps & 8B & 39.1 & 40.1 & 34.5 & 31.1 & 46.0 & 32.4 & 31.5 & 34.2 & 42.5 & 27.9 & 36.0 \\
Dispider~\cite{qian2025dispider} & 1 fps & 7B & 74.9 & 75.5 & 74.1 & 73.1 & 74.4 & 59.9 & 76.1 & 62.9 & 62.2 & 45.8 & 67.6 \\
StreamForest~\cite{zeng2025streamforest} & 1 fps & 7B & \underline{83.1} & \textbf{82.8} & 82.7 & 84.3 & 77.5 & 78.2 & 76.9 & 69.1 & 75.6 & \textbf{54.4} & 77.3 \\
SimpleStream~\cite{shen2026simplestream} & 4 & 8B & -- & -- & -- & -- & -- & -- & -- & -- & -- & -- & \underline{80.5} \\
\midrule
\multicolumn{14}{l}{\textit{\textcolor{gray}{Streaming VLMs (Qwen3-VL-4B)}}} \\
HERMES~\cite{zhang2026hermes} & 2 fps / 4K & 4B & 79.8 & 77.3 & 88.0 & \textbf{88.1} & \underline{79.9} & \textbf{85.7} & \textbf{84.3} & \textbf{73.6} & 73.7 & 41.5 & 78.2 \\
StreamTTT~\cite{chen2026streamttt} & 2 fps / 4K & 4B & -- & -- & -- & -- & -- & -- & -- & -- & -- & -- & \textbf{81.3} \\
\midrule
\rowcolor{default}
\textbf{\method} (Axis) & 2 fps / 2.4K & 4B & \textbf{84.3} & 68.8 & \underline{89.3} & 87.5 & 75.5 & 84.4 & \underline{80.6} & \underline{71.5} & \underline{83.8} & 37.2 & 79.0 \\
\rowcolor{default}
\textbf{\method} (Full) & 2 fps / 3K & 4B & \textbf{84.3} & 71.1 & \textbf{89.9} & \underline{87.8} & 76.7 & 84.4 & \underline{80.6} & 71.1 & \textbf{84.1} & 44.1 & 79.8 \\
\bottomrule
\end{tabular}%
}
\end{table*}

%% file: tbl/appendix/ovo_across_M.tex
\begin{table*}[t]
\centering
\caption{
\textbf{Results on OVO-Bench across $L_{\mathrm{mem}}$ numbers at inference.}
Note that we use the model trained with 2K/2K split and fix $c_{\mathrm{local}}$ to 2K during inference. Retaining at least 4 recent snapshots demonstrate better performance across subsets, especially on backward.
}
\label{tab:ovo-across-m}
\resizebox{\textwidth}{!}{%
\begin{tabular}{l *{6}{c}>{\columncolor{gray!10}}c *{3}{c}>{\columncolor{gray!10}}c *{3}{c}>{\columncolor{gray!10}}c}
\toprule
\multirow{2}{*}{$L_{\mathrm{mem}}$} & \multicolumn{7}{c}{\bf Real-Time Visual Perception} & \multicolumn{4}{c}{\bf Backward Tracing} & \multicolumn{4}{c}{\bf Forward Active Responding} \\
\cmidrule(lr){2-8}\cmidrule(lr){9-12}\cmidrule(lr){13-16}
& OCR & ACR & ATR & STU & FPD & OJR & Avg. & EPM & ASI & HLD & Avg. & REC & SSR & CRR & Avg. \\
\midrule
0 & 90.6 & 78.9 & 75.9 & 66.9 & 73.3 & 79.9 & 77.6 & 53.9 & 58.1 & 54.3 & 55.4 & 26.6 & 65.2 & 43.8 & 45.2 \\
1 & 87.9 & 78.9 & 75.0 & 65.2 & 75.2 & 79.3 & 76.9 & 55.5 & 57.1 & 54.1 & 55.7 & 25.9 & 65.8 & 43.3 & 45.0 \\
2 & 90.6 & 78.9 & 74.1 & 67.4 & 72.3 & 76.6 & 76.7 & 53.5 & 60.1 & 54.3 & 56.0 & 25.4 & 66.3 & 43.8 & 45.1 \\
4 & 89.3 & 82.6 & 75.0 & 68.0 & 74.3 & 81.0 & 78.3 & 54.9 & 58.1 & 60.8 & 57.9 & 25.1 & 66.8 & 43.8 & 45.2 \\
\rowcolor{default} 8  & 89.3 & 84.4 & 74.1 & 68.0 & 74.3 & 79.3 & 78.2 & 55.6 & 59.5 & 60.8 & \bf 58.6 & 24.8 & 66.8 & 44.5 & \bf 45.4 \\
16 & 89.3 & 83.5 & 75.0 & 68.0 & 75.2 & 79.9 & \bf 78.5 & 55.6 & 59.5 & 59.7 & 58.2 & 24.8 & 66.8 & 44.5 & \bf 45.4 \\
\bottomrule
\end{tabular}%
}
\end{table*}